\documentclass[conference,10pt,a4paper]{IEEEtran}
\IEEEoverridecommandlockouts
\usepackage{amsmath,amssymb}
\usepackage{graphicx}
\usepackage{booktabs}
\usepackage{multirow}
\usepackage{array}
\usepackage{bm}
\usepackage{algorithm}
\usepackage{algorithmic}
\usepackage[caption=false]{subfig}
\usepackage{url}
\usepackage{balance}
\usepackage{balance}
\begin{document}
\bstctlcite{IEEEtranBSTCTL}
	
\title{Generating PCG from ECG Using a Diffusion Transformer Trained via Latent Flow Matching\thanks{Accepted for publication at IEEE ICCA 2026. \copyright\ 2026 IEEE.}}
	
\author{\IEEEauthorblockN{Mahmoud Fakhry and Mario Mart\'inez Vitutia}
		\IEEEauthorblockA{CEIEC, Universidad Francisco de Vitoria\\
			Ctra.\ M-515 Pozuelo-Majadahonda Km.\ 1, 28223 Pozuelo de Alarc\'on, Madrid, Spain}}
	
\maketitle
	
\begin{abstract}
Electrocardiography (ECG) and phonocardiography (PCG) provide complementary insights into cardiac electromechanical coupling; however, the acquisition of high-fidelity, synchronized multimodal datasets is often constrained by the susceptibility of PCG to sensor placement variability and environmental artifacts. To address this scarcity of data, we propose a generative framework for synthesizing PCG waveforms conditioned on ECG signals. The architecture employs a variational autoencoder (VAE) to compress PCG into a latent temporal space and a deterministic convolutional encoder to embed ECG, whereas a diffusion transformer (DiT) models the velocity field of the compressed PCG via rectified flow matching (RFM). The ECG embedding conditions the DiT through adaptive layer normalization (AdaLN), and classifier-free guidance (CFG) combines the ECG-conditioned and unconditional velocity predictions during sampling. We evaluated the proposed model on the EPHNOGRAM dataset using subject-independent development cross-validation with a fixed independent test cohort. Among six architectural configurations, the optimal model achieves a spectral coherence of 0.2236, an envelope Pearson correlation of 0.3086, and a waveform SNR of $-$0.610 dB, outperforming previously reported LSTM results in coherence and correlation, but not in SNR. However, the absolute values remain modest, and further validation on downstream tasks is needed to establish the clinical usefulness of the generated signals. From an explainability perspective, attribution analyses show that model sensitivity is concentrated on the dominant waveform complexes, with secondary contributions in lower-amplitude regions. These results support latent DiT-AdaLN-RFM as a promising framework for generating PCG from ECG.
\end{abstract}
	
\begin{IEEEkeywords}
Cardiovascular diseases, ECG-to-PCG translation, VAE latent space, rectified flow matching, diffusion transformer, adaptive normalization.
\end{IEEEkeywords}
	
	\section{Introduction}
Cardiovascular disease (CVD) remains the leading cause of mortality worldwide, accounting for approximately 32\% of annual deaths \cite{who2021cvd}. Early detection and continuous monitoring of high-risk patients are fundamental for reducing fatal events \cite{cowie2016ehealth, FAKHRY2024}, and wearable devices democratize cardiac monitoring outside clinical settings \cite{bayoumy2021smart}. Each diagnostic modality reflects a unique biophysical phenomenon. Medical imaging \cite{brown2014magnetic,kher2021comprehensive} provides structural and hemodynamic details, but is costly and non-portable. Photoplethysmography (PPG) \cite{allen2007photoplethysmography,castaneda2018review} tracks peripheral hemodynamics but is ``electrically blind'' to depolarization timing. ECG \cite{gacek2012ecg,kligfield2007recommendations} is the reference for rhythm and ischemic events but conveys limited information on mechanical efficiency or valve state. PCG \cite{abbas2009phonocardiography,nabih2017review,Fakhry2025} captures valve closure and turbulent flow, enabling the noninvasive detection of murmurs that may be electrically invisible. Thus, ECG and PCG form a unique electromechanical synergy that is suitable for portable remote monitoring.

Joint analysis of ECG and PCG improves diagnostic accuracy relative to either modality alone \cite{li2021prediction,calzoni2025bimodal}, and accurate synchronization is required to estimate temporal biomarkers, such as electromechanical activation time \cite{chao2010electromechanical} and to support robust heart sound segmentation \cite{springer2016logistic}. However, paired and annotated datasets remain limited because PCG is more difficult to acquire than ECG. Therefore, synthesizing PCG from ECG may support data augmentation and multimodal analysis, although synthesis alone does not establish privacy protection, which requires explicit threat modeling \cite{rayavarapu2023employing}. Mutual synthesis of ECG and PCG via shared temporal dependencies was shown in \cite{karimi2025bidirectional}, and cross-learning of common latent representations was explored in \cite{karimi2025cross}; however, neither work provides a latent generative model with strong cross-subject generalization.

Deep generative models enable cross-modal translation, decoding speech from EEG \cite{Defossez2023}, reconstructing ECG from PPG \cite{Tian_2023,penguin2026}, and translating PPG into arterial blood pressure \cite{ibtehaz2022ppg2abp}. Variational autoencoders (VAEs) compress 1D sequences into compact latent spaces for PCG modeling \cite{xu2025hldm}, and classifier-free guidance (CFG) has been adapted for synthesizing EEG \cite{klein2024synthesizingeegcdf}. Flow matching has advanced from image synthesis \cite{esser2024scaling} to PPG-based vital sign reconstruction \cite{penguin2026}. Stochastic interpolants \cite{AlbergoV23} unify flow matching, score-based diffusion, and optimal transport. Refs.~\cite{lipman2023flow,liu2022flow} formalized conditional flow matching and rectified flow, with extensions for optimal transport geometries \cite{tong2023improving}.

PENGUIN \cite{penguin2026} employs a raw-space S5 backbone, a diffusion transformer (DiT) with feature-wise linear modulation (FiLM) conditioning, and Heun's method for synthesizing ECG and other vital signs from PPG. The LSTM-based framework in \cite{karimi2025cross}, which performs ECG-to-PCG reconstruction, demonstrates limited cross-subject generalization (Pearson correlation of 0.03 on unseen subjects) and reduced high-frequency fidelity due to waveform over-smoothing. In contrast, we develop an efficient model to generate PCG from ECG in a VAE latent space, leveraging compact representations \cite{Lopez2020AUTOENCODINGVB,Fakhry2026b}, rectified flows for learning deterministic transport maps \cite{liu2022flow,lipman2023flow}, and a DiT with adaptive layer normalization (AdaLN) to model long-range dependencies \cite{vaswani2017attention,raschka2024build}. CFG further supports conditional generation \cite{ho2022classifier}, and an Euler solver is used for sampling. Although these generative components have been investigated for physiological signal generation, their integration for latent-space cross-modal PCG synthesis from ECG distinguishes our approach from the aforementioned models. This work makes three contributions:
\begin{enumerate}
	\item \textbf{Latent rectified-flow architecture.} Frozen VAE, RFM, and DiT with AdaLN jointly model the electromechanical coupling in a compressed latent space, capturing long-range temporal dependencies while shortening the transformer input sequence.
	\item \textbf{Decoupled two-stage optimization with CFG.} Acoustic latent compression is isolated from conditional velocity field estimation, enabling tunable conditioning at inference without requiring an auxiliary classifier.
	\item \textbf{Cross-subject generalization and interpretability.} Subject-independent evaluation yields higher envelope correlation and spectral coherence than values reported for an LSTM baseline under a different pipeline, and attention-rollout and integrated-gradient analyses assess whether sensitivity concentrates on physiologically plausible ECG regions without establishing physiological plausibility or excluding spurious correlations.
\end{enumerate}

\section{ECG and PCG: Acquisition, Correspondence, and Dataset}
\begin{figure}[!t]
		\centering
		\includegraphics[width=1\columnwidth]{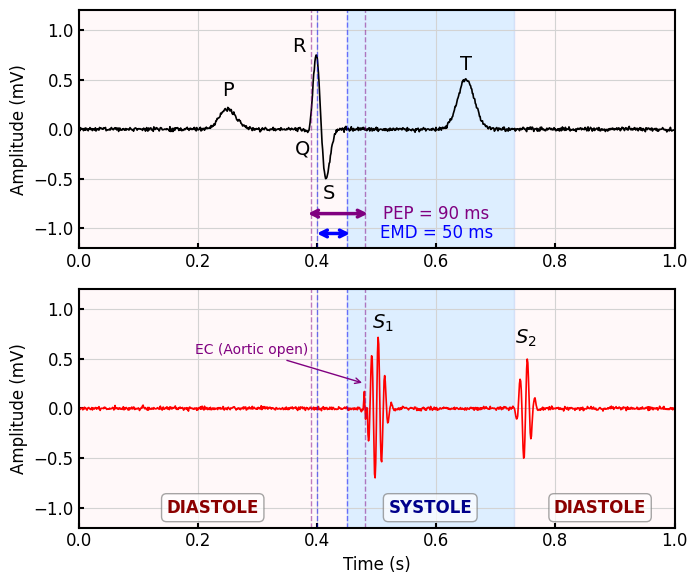}
		\caption{Simulated ECG (top) and PCG (bottom) over a single cardiac cycle. The pink and blue regions denote diastole and systole bounded by $S_1$ and $S_2$; an ejection click (EC) marks aortic valve opening. The dashed lines mark the Q-wave, R-wave, $S_1$ onset, and EC. EMD (R-wave to $S_1$ onset) is 50~ms; PEP (Q-wave to EC) is 90~ms.}
		\label{fig:fig1}
	\end{figure}

A cardiac cycle alternates systolic and diastolic phases. ECG records myocardial depolarization and repolarization via surface electrodes \cite{gacek2012ecg}; it is a low-amplitude (0.5--5~mV) signal with a clinically relevant content of 0.05--150~Hz \cite{kligfield2007recommendations}, comprising the P wave, QRS complex, and T wave. The PCG captures acoustic vibrations from valve closure and flow turbulence \cite{abbas2009phonocardiography,Fakhry2026}, acquired at standard auscultation sites, with a dominant content of 20--800~Hz, including $S_1$, $S_2$, murmurs, and extra sounds. Figure~\ref{fig:fig1} shows sketches of one synchronized cycle with the pre-ejection period (PEP) and electromechanical delay (EMD) annotated.
	
Electrical excitation precedes mechanical contraction; the QRS complex precedes $S_1$ (atrioventricular valve closure), and the T wave precedes $S_2$ (semilunar valve closure). ECG offers high temporal resolution but limited information on valve integrity, whereas PCG provides direct evidence of valve events, but is susceptible to noise, sensor placement, and anatomical variability. This causal coupling enables cross-modal feature extraction, segmentation, and modality transformation, which cannot replace the original modality but supports detection, augmentation, and privacy-aware assessments.
	
	\subsection{Dataset}
	The EPHNOGRAM dataset \cite{kazemnejad2024ephnogram} contains 69 simultaneous ECG--PCG recordings (30~s or 30~min) from 24 male subjects aged 23--29 years (mean 25.4), spanning seven physical-activity scenarios with per-channel quality annotations (Good, Noisy, Saturated, Disconnected, Partially Saturated). Recordings include resting, walking, running, and biking, allowing analysis under physical stress. In this study, recordings with a ``good'' ECG and PCG were segmented into non-overlapping 5-s windows, yielding 13368 paired segments. Non-overlapping windows avoid direct duplication, but segments from the same recording remain dependent; therefore, subject-level partitioning was used to prevent leakage. The cohort is limited to young, healthy males, so the results do not extend to females, older adults, or pathological rhythms.
	
	\section{Proposed Model}
\begin{figure}[!t]
		\centering
		\includegraphics[width=\columnwidth]{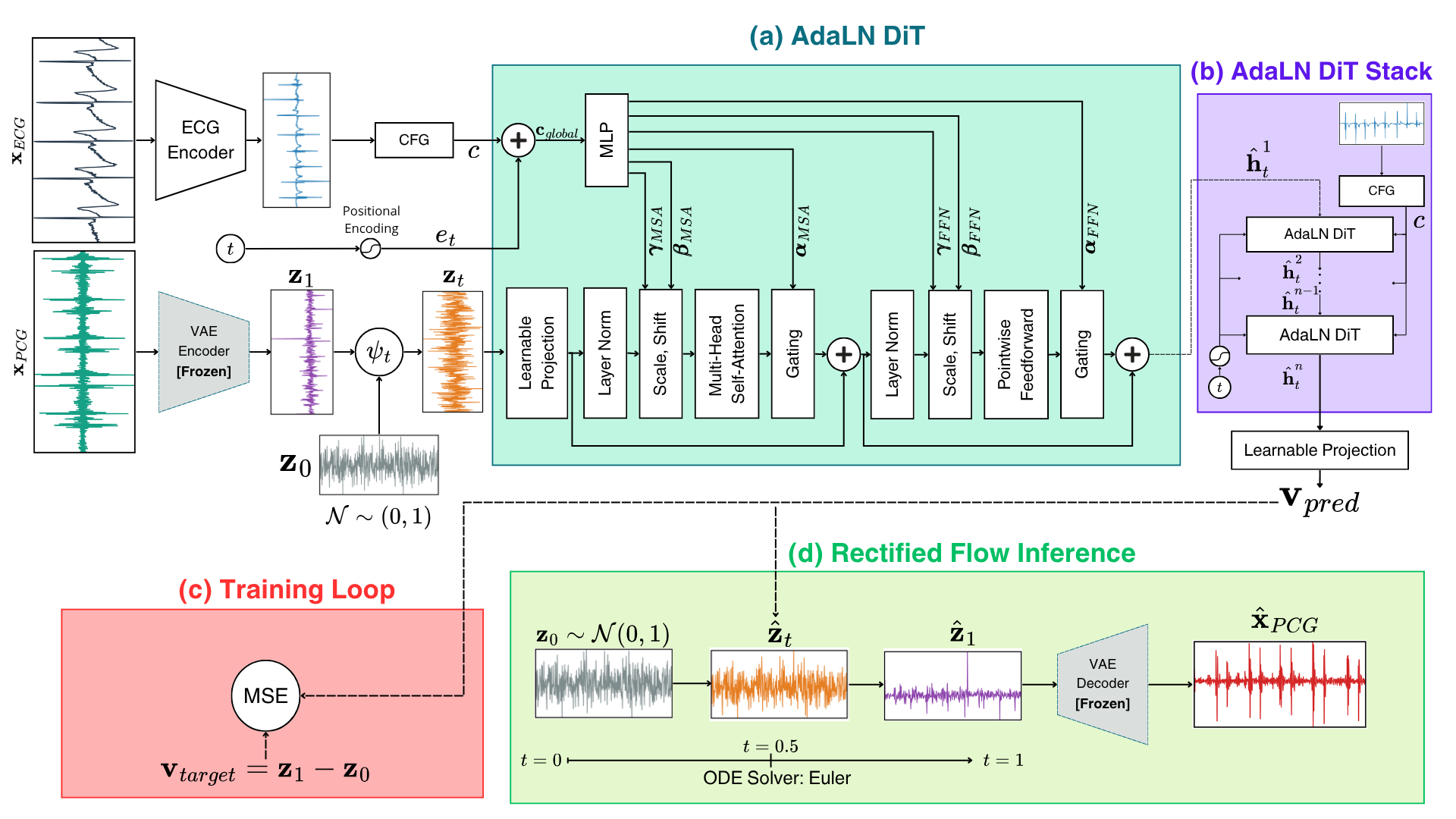}
		\caption{Latent DiT-AdaLN-RFM framework. (a) Latent RFM: The ECG encoder produces $\mathbf{c}$, frozen VAE maps PCG to $\mathbf{z}_1$, and noise $\mathbf{z}_0$ is interpolated to $\mathbf{z}_t$. (b) DiT-AdaLN blocks with MSA, adaptive scale/shift/gating, and gated FFN. (c) Training minimizes the MSE to $\mathbf{v}_{target}=\mathbf{z}_1-\mathbf{z}_0$. (d) Euler ODE integration followed by frozen VAE decoding yields $\hat{\mathbf{x}}_{PCG}$.}
		\label{fig:fig3}
	\end{figure}

	Figure~\ref{fig:fig3} shows the block diagram of the proposed model. The 5-s PCG $\mathbf{x}_{PCG}$ is downsampled and encoded into a latent $\mathbf{z}_1$ using a pretrained frozen VAE. Instead of iterative denoising along curved trajectories, RFM constructs a deterministic linear path from Gaussian noise $\mathbf{z}_0\sim\mathcal{N}(\mathbf{0},\mathbf{I})$ to $\mathbf{z}_1$. The DiT operates on the intermediate state $\mathbf{z}_t$ conditioned on $\mathbf{c}$ via AdaLN, predicting the velocity field $\mathbf{v}_\theta(\mathbf{z}_t,t,\mathbf{c})$. ECG $\mathbf{x}_{ECG}$ is downsampled and encoded into the conditioning vector $\mathbf{c}$, whose entries are randomly replaced by a null token $\emptyset$ with probability $p_{drop}$ to enable the CFG. The resulting vector generates modulation parameters $(\bm\gamma,\bm\beta,\bm\alpha)$ that adaptively normalize the latent features within the transformer. Training minimizes the MSE between $ \mathbf{v}_{pred}\leftarrow \mathbf{v}_\theta(\mathbf{z}_t,t,\mathbf{c})$ and $\mathbf{v}_{target}=\mathbf{z}_1-\mathbf{z}_0$, unlike noise-prediction diffusion. At inference, the velocity field $\mathbf{v}_\theta(\mathbf{z}_t,t,\mathbf{c})$ is integrated from $t=0$ to $1$ using an Euler ODE solver, and the frozen decoder maps $\hat{\mathbf{z}}_1$ to $\hat{\mathbf{x}}_{PCG}$.
	
	\subsection{Dimensionality Reduction and Latent Space}
	Raw recordings contain redundant temporal information that hinders convergence. We apply (i) universal downsampling following the Nyquist-Shannon criterion $f_s\geq 2f_{max}$ with anti-aliasing filtering, (ii) probabilistic VAE compression for PCG, and (iii) deterministic encoder compression for ECG.
		\subsubsection{VAE-based PCG compression}
	The encoder predicts the parameters of $q_\phi(\mathbf{z}|\mathbf{x})$, a mean $\bm\mu$ and log-variance $\log\bm\sigma^2$; the latent is sampled by reparameterization,
	\begin{equation}
		\mathbf{z}=\bm\mu+\bm\sigma\odot\bm\epsilon,\qquad \bm\epsilon\sim\mathcal{N}(\mathbf{0},\mathbf{I}),
	\end{equation}
	and transposed convolutions decode $\mathbf{z}$ to $\hat{\mathbf{x}}$. Training minimizes
	\begin{equation}
		\mathcal{L}_{VAE}=\|\mathbf{x}-\hat{\mathbf{x}}\|_1+\lambda_{\mathrm{KL}}\,D_{KL}\!\left(q_\phi(\mathbf{z}|\mathbf{x})\,\|\,\mathcal{N}(\mathbf{0},\mathbf{I})\right),
		\label{eq:vae_loss}
	\end{equation}
	where $\lambda_{\mathrm{KL}}$ balances regularization and fidelity \cite{kingma2014auto}. We cap $\lambda_{\mathrm{KL},\max}=5\times10^{-4}$ with a 10-epoch linear warm-up. Higher values ($\lambda_{\mathrm{KL}}\geq10^{-3}$) attenuated the high-frequency content and $S_1/S_2$ amplitude fidelity, whereas lower values ($<10^{-4}$) produced a discontinuous latent manifold that hindered flow-matching convergence.
	
	\subsubsection{Encoder-based ECG compression}
	Because ECG is a deterministic conditioning input, the probabilistic bottleneck and decoder are omitted. A deterministic encoder sharing the VAE convolutional backbone maps $\mathbf{x}_{ECG}$ to $\mathbf{c}\in\mathbb{R}^{n\times d}$, extracting QRS and rhythm features at low cost and providing a noise-robust representation aligned with the PCG latent scale.
	
	\subsection{Rectified Flow Matching}
	The transport path between $\mathbf{z}_0\sim\mathcal{N}(\mathbf{0},\mathbf{I})$ and $\mathbf{z}_1\sim\pi_1$ is a straight line \cite{liu2022flow,AlbergoV23}:
	\begin{equation}
		\mathbf{z}_t\triangleq\psi_t(\mathbf{z}_0,\mathbf{z}_1)=(1-t)\mathbf{z}_0+t\mathbf{z}_1,\quad t\in[0,1],
		\label{eq:interpolation}
	\end{equation}
	with conditional target velocity
	\begin{equation}
		\mathbf{v}_{target}\triangleq\frac{d\mathbf{z}_t}{dt}=\mathbf{z}_1-\mathbf{z}_0.
		\label{eq:conditional_velocity}
	\end{equation}
	Since endpoints are unavailable at generation, a network regresses onto this target:
	\begin{equation}
		\mathcal{L}_{RFM}(\theta)=\mathbb{E}_{t,\mathbf{c},\mathbf{z}_0,\mathbf{z}_1}\!\left[\|\mathbf{v}_\theta(\mathbf{z}_t,t,\mathbf{c})-(\mathbf{z}_1-\mathbf{z}_0)\|^2\right],
		\label{eq:rfm_loss}
	\end{equation}
	and sampling solves
	\begin{equation}
		\frac{d\mathbf{z}_t}{dt}=\mathbf{v}_\theta(\mathbf{z}_t,t,\mathbf{c}),\quad\mathbf{z}_0\sim\mathcal{N}(\mathbf{0},\mathbf{I}),\quad t\in[0,1].
		\label{eq:ode_inference}
	\end{equation}
	Iterative rectification replaces random coupling with straighter couplings, reducing trajectory curvature and enabling few-step Euler integration.
	
	\subsection{DiT with Adaptive Layer Normalization}
	DiT replaces convolutional U-Net inductive biases with the global receptive field of self-attention \cite{peebles2023scalablediffusionmodelstransformers}, which suits heart sounds whose rhythmic structure extends beyond local receptive fields. DiT parameterizes
	\begin{equation}
		\mathbf{v}_\theta:(\mathbf{z}_t,t,\mathbf{c})\longrightarrow\mathbf{v}_{pred}.
	\end{equation}
	DiT inputs are the noisy latent $\mathbf{z}_t$, the time embedding $\mathbf{e}_t$, and the ECG conditioning $\mathbf{c}$. Instead of cross-attention, AdaLN modulates the hidden-state statistics via scale $\bm\gamma$, shift $\bm\beta$, and gate $\bm\alpha$. Scalar $t$ is mapped to $\mathbf{e}_t\in\mathbb{R}^d$ by sinusoidal encoding,
	\begin{equation}
		e_t(k)=\begin{cases}\sin\!\left(t\cdot10000^{-2i/d}\right), & k=2i\\[2pt]\cos\!\left(t\cdot10000^{-2i/d}\right), & k=2i+1,\end{cases}
	\end{equation}
	and broadcast to $\mathbf{E}_t\in\mathbb{R}^{n\times d}$ to form position-sensitive conditioning tokens
	\begin{equation}
		\mathbf{c}_{\mathrm{pos}}=\mathbf{c}+\mathbf{E}_t\in\mathbb{R}^{n\times d},
		\label{eq:c_pos}
	\end{equation}
	which are mean-pooled to a global vector
	\begin{equation}
		\mathbf{c}_g=\frac{1}{n}\sum_{p=1}^{n}\mathbf{c}_{\mathrm{pos}}^{(p)}\in\mathbb{R}^{d}.
		\label{eq:pooled_c_pos}
	\end{equation}
	A two-layer MLP with SiLU produces six modulation vectors,
	\begin{equation}
		\begin{gathered}{}[\bm\gamma_{MSA},\bm\beta_{MSA},\bm\alpha_{MSA},\bm\gamma_{FFN},\bm\beta_{FFN},\bm\alpha_{FFN}]\\{}=\mathrm{MLP}\!\left(\mathrm{SiLU}(\mathbf{c}_g)\right)\end{gathered},
		\label{eq:mod_params}
	\end{equation}
	split into self-attention and feed-forward sets of dimension $d_{model}$. With layer normalization lacking learned affine parameters,
	\begin{equation}
		\mathrm{AdaLN}(\mathbf{h}_t,\bm\gamma,\bm\beta)=\bm\gamma\odot\mathrm{LN}(\mathbf{h}_t)+\bm\beta,
		\label{eq:adaln}
	\end{equation}
	and residual updates are sigmoid-gated,
	\begin{equation}
		\mathbf{h}_t\leftarrow\mathbf{h}_t+\sigma(\bm\alpha)\odot f\!\left(\mathrm{AdaLN}(\mathbf{h}_t,\bm\gamma,\bm\beta)\right),
		\label{eq:gated_residual}
	\end{equation}
	bounding gate values in $[0,1]$. The two sublayers are
	\begin{equation}
		\hat{\mathbf{h}}_t=\mathbf{h}_t+\sigma(\bm\alpha_{MSA})\odot\mathrm{MSA}\!\left(\mathrm{AdaLN}(\mathbf{h}_t,\bm\gamma_{MSA},\bm\beta_{MSA})\right),\label{eq:block_msa}
	\end{equation}
	\begin{equation}
		\begin{split}\mathbf{h}_t^{\mathrm{out}}&=\hat{\mathbf{h}}_t+\sigma(\bm\alpha_{FFN})\odot\\&\quad\mathrm{FFN}_{\mathrm{GEGLU}}\!\left(\mathrm{AdaLN}(\hat{\mathbf{h}}_t,\bm\gamma_{FFN},\bm\beta_{FFN})\right),\end{split}\label{eq:block_ffn}
	\end{equation}
	with
	\begin{equation}
		\mathrm{FFN}_{\mathrm{GEGLU}}(\mathbf{x})=W_{\mathrm{out}}\!\left(W_g\mathbf{x}\odot\mathrm{GELU}(W_{\mathrm{lin}}\mathbf{x})\right).
		\label{eq:geglu}
	\end{equation}
    
	The final AdaLN and linear projection estimate the velocity. Zero-initializing the output projection forces $\mathbf{v}_{pred}=\mathbf{0}$ initially, establishing identity mapping, preventing early loss spikes, and accelerating convergence. Replacing cross-attention with AdaLN avoids quadratic conditioning cost on long audio latents. The sinusoidal embedding encodes flow time, and the ECG embedding conditions the transformer through AdaLN.
	
	\subsection{Classifier-Free Guidance}
	CFG \cite{ho2022classifier} controls conditioning without an auxiliary classifier. During training, $\mathbf{c}$ is dropped with $p_{drop}=0.15$ and replaced by a zero null token, forcing the network to learn both joint and marginal distributions. At inference, a guidance scale $w$ gives
	\begin{equation}
		\mathbf{v}_\theta^{guided}=\mathbf{v}_\theta(\mathbf{z}_t,t,\emptyset)+w\left(\mathbf{v}_\theta(\mathbf{z}_t,t,\mathbf{c})-\mathbf{v}_\theta(\mathbf{z}_t,t,\emptyset)\right).
		\label{eq:cfg_velocity}
	\end{equation}
	For $w>1$, the guided prediction extrapolates beyond the conditional velocity in the direction of the difference between the conditional and unconditional predictions.
	
\subsection{Training and Inference Pipeline}
Algorithm~\ref{alg:ecg2pcg_pipeline} summarizes the pipeline. \textbf{Phase~1} trains the 1D VAE on PCG alone with $\ell_1$ reconstruction plus KL warm-up, then freezes the encoder and decoder. The evaluation does not directly assess $S_1/S_2$ timing or morphology, murmur harmonics, PEP, or EMD in the generated signals. \textbf{Phase~2} jointly trains the DiT and ECG encoder: the PCG is encoded to $\mathbf{z}_1$, the ECG to $\mathbf{c}$ (stochastically nulled), and $\mathbf{z}_t$ is interpolated from $\mathbf{z}_0$. The gradients flow only through the DiT and ECG encoder. \textbf{Inference} integrates the guided velocity field over $N$ Euler steps from noise and decodes $\hat{\mathbf{z}}_1$. This decoupling (i) isolates gradients to stabilize the latent space, (ii) avoids quadratic cross-attention conditioning, and (iii) allows post-hoc tuning of $w$ without retraining.
	
	\begin{algorithm}[!t]
		\caption{ECG-to-PCG translation via DiT-AdaLN-RFM}
		\label{alg:ecg2pcg_pipeline}
		\footnotesize
		\begin{algorithmic}[1]
			\REQUIRE Paired $\mathcal{D}=\{(\mathbf{x}_{PCG}^{(i)},\mathbf{x}_{ECG}^{(i)})\}$, $p_{drop}=0.15$, $w=2.5$, $N=25$
			\ENSURE $\hat{\mathbf{x}}_{PCG}$
			\STATE \textbf{Phase 1: VAE pretraining}
			\FOR{each epoch}
			\STATE $\bm\mu,\log\bm\sigma^2\gets\mathrm{Enc}_\phi(\mathbf{x}_{PCG})$; $\mathbf{z}_1\gets\bm\mu+\bm\sigma\odot\bm\epsilon$
			\STATE $\hat{\mathbf{x}}_{PCG}\gets\mathrm{Dec}_\phi(\mathbf{z}_1)$; update $\phi$ by Eq.~\eqref{eq:vae_loss}
			\ENDFOR
			\STATE Freeze $\mathrm{Enc}_\phi$, $\mathrm{Dec}_\phi$
			\STATE \textbf{Phase 2: Conditional RFM-DiT optimization}
			\FOR{each step}
			\STATE $\mathbf{z}_1\gets\mathrm{Enc}_\phi(\mathbf{x}_{PCG})$; $\mathbf{c}\gets\mathrm{ECG\_Enc}_\psi(\mathbf{x}_{ECG})$; $t\in[0,1]$
			\STATE With probability $p_{drop}$, set $\mathbf{c}\gets\emptyset$
			\STATE $\mathbf{z}_0\sim\mathcal{N}(\mathbf{0},\mathbf{I})$; $\mathbf{z}_t\gets(1-t)\mathbf{z}_0+t\mathbf{z}_1$
			\STATE $\mathbf{v}_\theta\gets\mathrm{DiT}_\theta(\mathbf{z}_t,\mathbf{e}_t,\mathbf{c})$; update $\theta,\psi$ by Eq.~\eqref{eq:rfm_loss}
			\ENDFOR
			\STATE \textbf{Phase 3: Guided inference}
			\STATE $\mathbf{c}\gets\mathrm{ECG\_Enc}_\psi(\mathbf{x}_{ECG}^{test})$, $\mathbf{z}_t\gets\mathbf{z}_0\sim\mathcal{N}(\mathbf{0},\mathbf{I})$, $\Delta t\gets1/N$
			\FOR{$k=1$ \TO $N$}
			\STATE $\mathbf{v}^{guided}\gets$ Eq.~\eqref{eq:cfg_velocity}; $\mathbf{z}_{t+\Delta t}\gets\mathbf{z}_t+\Delta t\,\mathbf{v}^{guided}$; $t\gets t+\Delta t$
			\ENDFOR
			\STATE \textbf{Return} $\hat{\mathbf{x}}_{PCG}\gets\mathrm{Dec}_\phi(\mathbf{z}_t)$
		\end{algorithmic}
	\end{algorithm}
	
\section{Experimental Analysis}
Experiments use EPHNOGRAM \cite{kazemnejad2024ephnogram} with 13368 paired 5-s clips, split into 11556 for development (approximately patient-wise 5-fold cross-validation) and 1812 for testing. The performance was assessed by spectral coherence (frequency accuracy), envelope Pearson correlation (temporal alignment), and SNR (reconstruction quality). An ablation over the hidden dimension, depth, and heads tracks training/validation loss over 300 epochs. Explainable AI (attention rollout and integrated gradients) probes whether clinically relevant ECG morphology drives synthesis, and the framework is benchmarked against an LSTM baseline \cite{karimi2025cross} under a cross-subject protocol.
	
\subsection{Data Splitting}
Only recordings with a ``Good'' ECG and PCG were used for training; ``Good'' ECG with ``Noisy'' PCG recordings were withheld for independent testing, and unusable recordings were discarded. Of the 24 subjects, six (S004, S005, S009, S014, S015, and S018) had at least one test-quality recording and were withheld entirely, including their ``Both Good'' recordings, preventing any subject from contributing to both training and testing. The remaining 16 subjects (S001, S002, S003, S006, S007, S008, S010, S011, S012, S013, S016, S017, S019, S020, S023, and S024) formed the development set; S021 and S022 were excluded for unusable ECG. Segmentation yielded 11556 training/validation and 1812 independent-test segments. Each outer fold uses the same six test subjects, and the 16 development subjects rotate through validation such that each appears exactly once (three or four per fold). No test segment influenced parameter estimation, hyperparameter selection, or checkpoint selection.
	
	\subsection{Evaluation Metrics}
	\textbf{Spectral coherence} is estimated with a Welch-type estimator,
	\begin{equation}
		C_{x\hat{x}}(f)=\frac{|S_{x\hat{x}}(f)|^2}{S_{xx}(f)S_{\hat{x}\hat{x}}(f)},
	\end{equation}
	and averaged over 20--200~Hz; Welch averaging yields meaningful estimates for finite signals.
    
    \textbf{Envelope Pearson correlation} uses analytic envelopes
	\begin{equation}
		e[n]=|x[n]+j\mathcal{H}\{x[n]\}|,\qquad\hat{e}[n]=|\hat{x}[n]+j\mathcal{H}\{\hat{x}[n]\}|,
	\end{equation}
	quantifying temporal amplitude similarity such as 
\begin{equation}
\begin{aligned}
P_{e\hat{e}} &= \frac{\sum_{m=0}^{M-1} \big(e[m]-\mu_e\big)\big(\hat{e}[m]-\mu_{\hat{e}}\big)}{\sqrt{\sum_{m=0}^{M-1}\big(e[m]-\mu_e\big)^2}\;\sqrt{\sum_{m=0}^{M-1}\big(\hat{e}[m]-\mu_{\hat{e}}\big)^2}},\\[2pt]
\mu_e &= \frac{1}{M}\sum_{m=0}^{M-1} e[m], \qquad
\mu_{\hat{e}} = \frac{1}{M}\sum_{m=0}^{M-1} \hat{e}[m].
\end{aligned}
\end{equation}
    \textbf{Waveform SNR} is
	\begin{equation}
		\mathrm{SNR}=10\log_{10}\!\left(\frac{\sum_{n=0}^{M-1}x[n]^2}{\sum_{n=0}^{M-1}(x[n]-\hat{x}[n])^2}\right).
	\end{equation}
	A negative SNR indicates large reconstruction error relative to reference power; it is not evidence of superior physiology, and because references are noisy, SNR is a fidelity rather than denoising measure.
	
	\subsection{Preprocessing and Latent Representation}
	All segments were resampled to 2~kHz (10000 samples), covering PCG content below 800~Hz and ECG below 100~Hz, and bandpass-filtered with 5th-order Butterworth filters (25--800~Hz PCG, 0.5--100~Hz ECG). The 1D-VAE uses five stride-2 convolutional blocks ($1\!\to\!32\!\to\!64\!\to\!128\!\to\!256\!\to\!256$, kernel 4, padding 1, BatchNorm1D, SiLU), reducing temporal resolution by $2^5=32$; a final kernel-3 convolution maps 256 to 32 channels split into 16-dimensional $\bm\mu$ and $\log\bm\sigma^2$. Therefore, a 5-s segment maps to $[\bm\mu,\log\bm\sigma^2]\in\mathbb{R}^{312\times16}$ and $\mathbf{z}_1\in\mathbb{R}^{312\times16}$, that is, channel and temporal compression with preserved temporal organization. The decoder projects 16 to 256 channels (Kernel 3) and applies five ConvTranspose1D layers ($256\!\to\!256\!\to\!128\!\to\!64\!\to\!32\!\to\!32$, kernel 4, stride 2), and a final kernel-3 convolution with Tanh, giving $\mathbb{R}^{10000\times1}\!\to\!\mathbb{R}^{312\times16}\!\to\!\mathbb{R}^{10000\times1}$. The VAE was trained for 40 epochs with AdamW (lr $10^{-4}$, weight decay $10^{-5}$, and gradient clipping 1.0) using Eq.~\eqref{eq:vae_loss} with $\lambda_{\mathrm{KL},\max}=5\times10^{-4}$ and a 10-epoch warm-up.
	
	\subsection{Ablation Analysis}
	All ablations use the cross-subject protocol with metrics on raw outputs. Training and sampling settings were as follows: AdamW (lr $5\times10^{-5}$, weight decay $10^{-4}$), gradient clipping 1.0, 300 epochs with the best-validation checkpoint, MSE velocity loss, $p_{drop}=0.15$, Euler integration with $N=25$, and initial $w=2.5$; both CFG parameters were subsequently optimized.
	
	\subsubsection{Architectural sensitivity}
\begin{figure}[!t]
		\centering
		\includegraphics[width=\columnwidth]{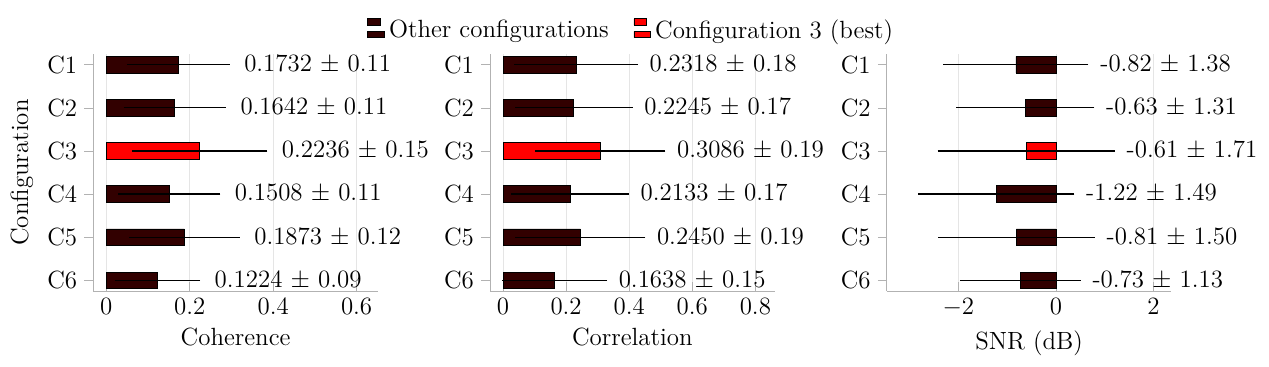}
		\caption{Quantitative metrics (mean $\pm$ std) for the six configurations described in Table \ref{tab:configs} with $p_{drop}=0.15$ and $w=2.50$; Configuration~3 is highlighted.}
		\label{fig:fig33}
	\end{figure}

	Six configurations vary $d_{model}$, depth $L$, and heads $H$ (Table~\ref{tab:configs}), spanning 1.76--39.51\,M parameters. Configuration~3 ($d_{model}=512$, $L=12$, $H=8$) achieved the best performance for all metrics (Figure~\ref{fig:fig33}): coherence $0.2236\pm0.15$, correlation $0.3086\pm0.19$, and SNR $-0.61\pm1.71$~dB. Because several factors vary jointly, the experiment does not isolate the width; the result is interpreted as a model selection. Relative to Configuration~1, Configuration~3 improves coherence from 0.1732 to 0.2236, correlation from 0.2318 to 0.3086, and SNR from $-0.82$ to $-0.61$~dB, indicating that additional capacity benefits this task. The controlled comparison of Configurations~4 and~5 ($d_{model}=256$, $H=4$; $L=4$ vs.\ $L=12$) shows that depth improves coherence from $0.1508\pm0.11$ to $0.1873\pm0.12$, correlation from $0.2133\pm0.17$ to $0.2450\pm0.19$, and SNR from $-1.22\pm1.49$ to $-0.81\pm1.50$~dB. Configurations~1--3 also increase the correlation (0.2245 and 0.2318 $\to$ 0.3086) and coherence (0.1642 and 0.1732 $\to$ 0.2236), supporting the higher-capacity choice without isolating the width, depth, or heads. Configuration~3 was used in all subsequent experiments.
	
	\begin{table}[!t]
		\centering
		\caption{Evaluated architectural configurations and parameter counts.}
		\label{tab:configs}
		\footnotesize
		\begin{tabular}{@{}lcccc@{}}
			\toprule
			\textbf{Config.} & $\bm{d_{model}}$ & $\bm{L}$ & $\bm{H}$ & \textbf{Params} \\
			\midrule
			C1 & 256 & 8 & 4 & 10.28\,M \\
			C2 & 128 & 8 & 2 & 2.95\,M \\
			C3 & 512 & 12 & 8 & 39.51\,M \\
			C4 & 256 & 4 & 4 & 5.55\,M \\
			C5 & 256 & 12 & 4 & 15.02\,M \\
			C6 & 128 & 4 & 2 & 1.76\,M \\
			\bottomrule
		\end{tabular}
	\end{table}
	
	\subsubsection{CFG optimization}
\begin{figure}[!t]
		\centering
		\includegraphics[width=\columnwidth]{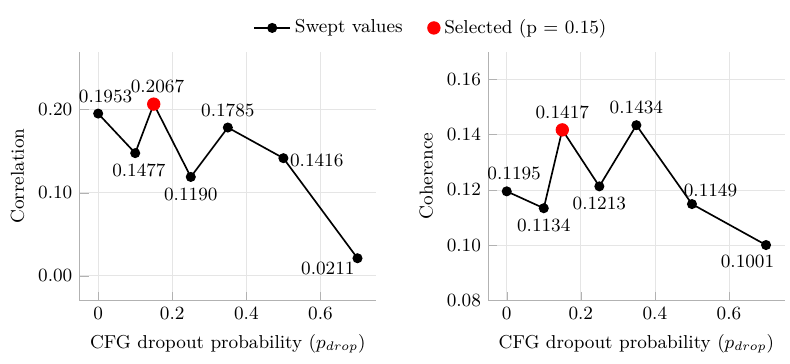}
		\caption{Effect of CFG dropout probability $p_{drop}$ (Configuration~3).}
		\label{fig:fig33a}
	\end{figure}

\begin{figure}[!t]
		\centering
		\includegraphics[width=\columnwidth]{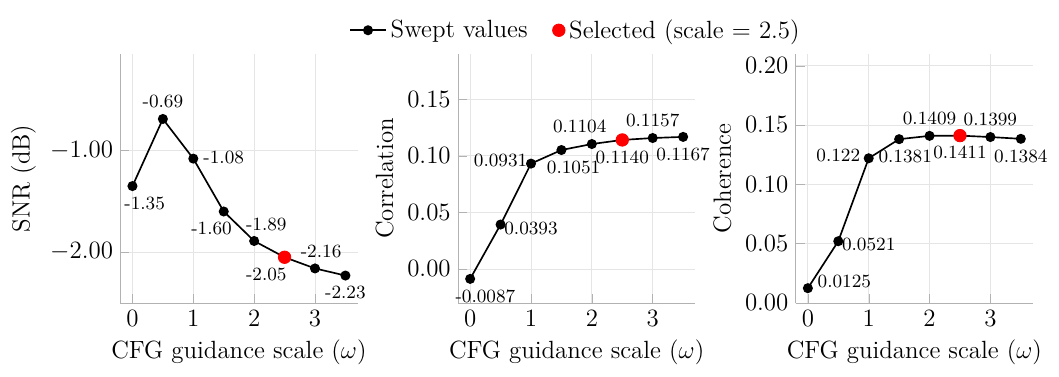}
		\caption{Effect of CFG guidance scale $w$ during inference (Configuration~3).}
		\label{fig:fig33b}
	\end{figure}

	  Figures~\ref{fig:fig33a} and~\ref{fig:fig33b} each report a single experiment. We first varied $p_{drop}$ (Figure~\ref{fig:fig33a}) using Configuration~3. The performance is nonmonotonic: $p_{drop}=0.15$ gives the highest correlation (0.2067) and high coherence (0.1417); $p_{drop}=0.35$ gives marginally higher coherence (0.1434) but lower correlation (0.1785); $p_{drop}\geq0.5$ degrades both; and $p_{drop}=0.1$ is poor. The joint trade-off favored $p_{drop}=0.15$.
	
	We then varied $w\in[0,3.5]$ (Figure~\ref{fig:fig33b}). Increasing $w$ from 0 to 2.5 increases the correlation from $-0.0087$ to $0.1140$ and the coherence from $0.0125$ to $0.1411$. Beyond 2.5, the correlation increases only marginally (0.1167 at $w=3.5$), while coherence falls to 0.1384. The SNR degrades from $- 0.69$ dB at $w=0.5$ to $- 2.23$ dB at $w=3.5$, revealing a trade-off between conditional alignment and signal-level fidelity. Therefore, we fixed $w=2.5$, which maximizes coherence while retaining a high correlation before SNR degradation.
	
	\subsection{Final Architecture}
	Configuration~3 ($d_{model}=512$, $L=12$, $H=8$; $p_{drop}=0.15$, $w=2.50$) is the final model. A $1\times1$ convolution maps $\mathbf{z}_t\in\mathbb{R}^{16}$ to 512 dimensions, and an MLP and sinusoidal embedder map $\mathbf{c}_g\in\mathbb{R}^{16}$ to 512-dimensional modulation space. Twelve DiT blocks apply AdaLN shift/scale/gate modulation, eight-head self-attention ($d_{head}=64$), and a pointwise FFN with an expansion ratio of 4.0 and GELU. The output stage applies AdaLN and a zero-initialized linear projection back to 16 dimensions, thereby stabilizing the velocity optimization. The parameter count (39.51\,M) corresponds to this final implementation.
	
	\subsection{Explainability}
\begin{figure}[!t]
		\centering
		\includegraphics[width=0.83\columnwidth]{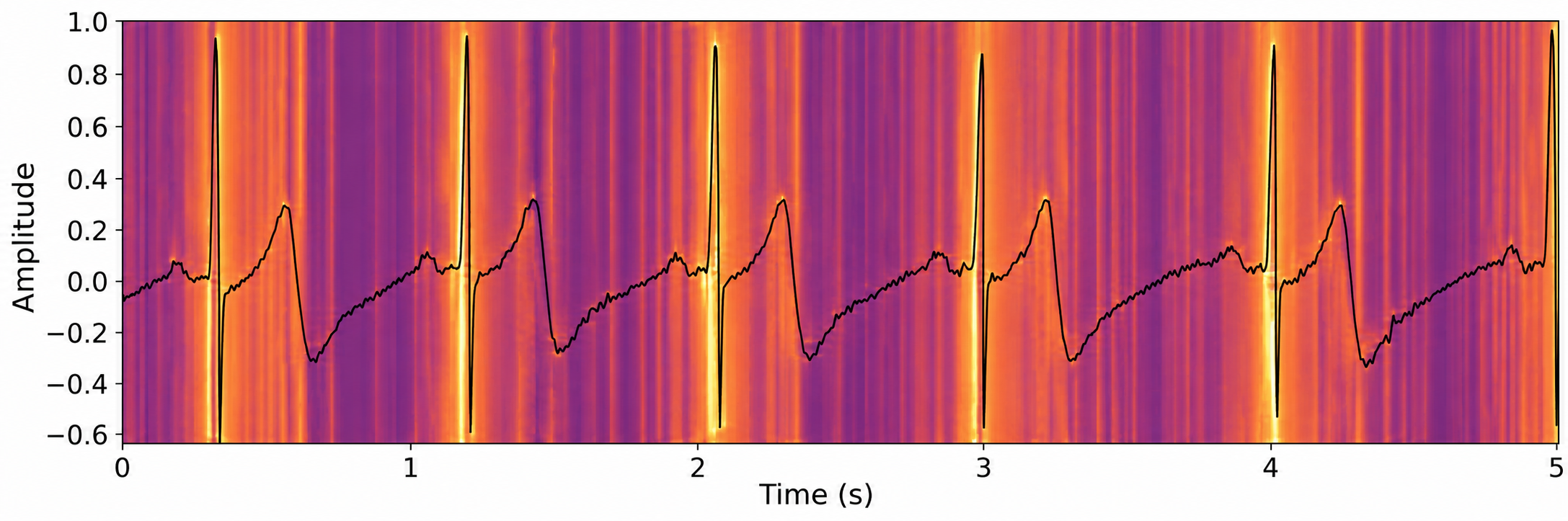}
		\caption{Attention rollout attribution: bands center on QRS complexes, indicating sensitivity to ventricular depolarization.}
		\label{fig:fig8}
	\end{figure}

\begin{figure}[!t]
		\centering
		\includegraphics[width=0.83\columnwidth]{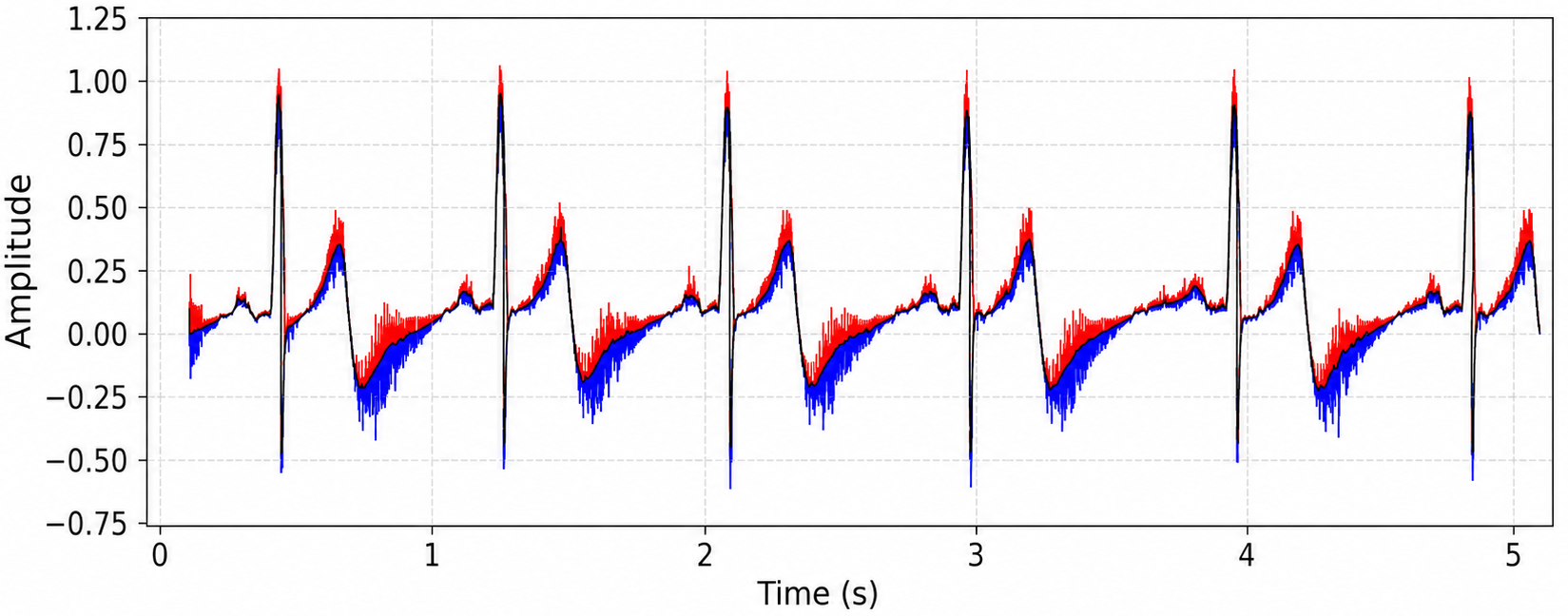}
		\caption{Integrated-gradient attribution: positive contributions at QRS complexes, weaker near T waves, and negative/low contributions in isoelectric segments.}
		\label{fig:fig9}
	\end{figure}

	Attention rollout recursively aggregates layer attention with residual-aware identity augmentation,
	\begin{equation}
		\tilde{\mathbf{A}}^{(l)}=\mathbf{A}^{(l)}+\mathbf{I},\qquad
		\mathbf{R}^{(l)}=\tilde{\mathbf{A}}^{(l)}\mathbf{R}^{(l-1)},\quad\mathbf{R}^{(0)}=\mathbf{I},
	\end{equation}
	yielding cumulative token influence. The rollout (Figure~\ref{fig:fig8}) shows bright bands centered on QRS complexes extending toward repolarization, with markedly lower attention paid to isoelectric intervals, indicating primary reliance on ventricular electrical activity, while not excluding spurious correlations. Integrated gradients,
	\begin{equation}
		\mathbf{IG}(\mathbf{x})=(\mathbf{x}-\mathbf{x}')\odot\!\int_{0}^{1}\!\nabla_{\mathbf{x}}F\!\left(\mathbf{x}'+\alpha(\mathbf{x}-\mathbf{x}')\right)d\alpha,
	\end{equation}
	with zero-ECG baseline $\mathbf{x}'$ and $\alpha\in[0,1]$ (numerically approximated), attributes importance per sample. Figure~\ref{fig:fig9} shows strong positive attributions at QRS complexes, weaker attributions near T waves, and low/negative attributions in PR/ST segments, consistent with electromechanical coupling and a clinically relevant reliance on depolarization and repolarization.
	
	\subsection{Comparison with State of the Art}
	The baseline LSTM \cite{karimi2025cross} could not be independently reimplemented because the publication lacks full algorithmic detail and no source code was available; values in Table~\ref{tab:comps} were therefore extracted from the manuscript under its closest cross-subject protocol and serve as reference points. Configuration~3 achieves correlation 0.31 vs.\ 0.03 and coherence 0.22 vs.\ 0.11. These figures are not directly comparable: the baseline reports waveform-level cross-correlation under a different pipeline, whereas ours is an envelope correlation; they indicate favorable relative behavior, not a verified improvement. The baseline reports a slightly higher SNR ($-0.10$ vs.\ $-0.61$~dB). This difference must be read cautiously: references contain environmental, sensor, and respiratory interference, and an ECG-conditioned generative model may suppress components unsupported by electrical activity; therefore, a noisy reference can penalize a cleaner and more structured output. Conversely, low-amplitude or over-smoothed outputs can yield a favorable SNR while losing a clinically relevant structure. The higher correlation and coherence suggest retained temporal and spectral information. Joint consideration of all three metrics and the fact that baseline values were not independently reproduced frame this as a reference comparison, while the cross-subject results are consistent with generalization under our protocol.
	
	\begin{table}[!t]
		\centering
		\caption{Comparison with the published SoTA baseline \cite{karimi2025cross}.}
		\label{tab:comps}
		\scriptsize
		\begin{tabular}{@{}lccc@{}}
			\toprule
			\textbf{Metric} & \textbf{SoTA} \cite{karimi2025cross} & \textbf{Proposed (Conf.~3)} & \textbf{Note} \\
			\midrule
			Pearson correlation & 0.03 & \textbf{0.31} & Different metric \\
			Spectral coherence & 0.11 & \textbf{0.22} & Different protocol \\
			SNR (dB) & \textbf{$-0.10$} & $-0.61$ & See discussion \\
			\bottomrule
		\end{tabular}
	\end{table}
		
\section{Conclusion}
This study demonstrated the feasibility of latent generative modeling for ECG-to-PCG synthesis, with potential for augmentation where synchronized cardiac signals are scarce. The framework combines a VAE for temporal compression with a transformer-based rectified flow model conditioned using AdaLN. Two-stage training decouples PCG representation learning from cross-modal generation, and CFG provides controllable inference conditioning. Preprocessing yielded 13368 paired 5-s segments.

Under subject-independent development cross-validation with a fixed independent test cohort, the best configuration achieved a coherence of 0.2236, correlation of 0.3086, and SNR $-0.610$~dB, above reported LSTM values in coherence and correlation but not in SNR. These values remain modest; the negative SNR reflects waveform error, and the cohort is young and healthy. Larger transformers improved correlation and coherence, although width, depth, and heads varied jointly. Attributions concentrated around QRS complexes, with weaker contributions near T waves, consistent with reliance on depolarization but not excluding spurious correlations; the authors did not report VAE-only reconstruction of $S_1/S_2$ morphology.

Future studies should pursue cross-cohort validation with larger, more diverse, and pathological datasets; domain adaptation; and reproducible baselines. Extending the framework to other modality translations and clinical conditioning could enable pathology-specific synthesis, and downstream evaluation should test whether synthetic PCG improves murmur detection and heart sound classification.

\clearpage
\balance
\small
\linespread{0.975}\selectfont
\bibliographystyle{IEEEtran}
\bibliography{refs}

\end{document}